\pdfoutput=1
\documentclass[10pt,twocolumn,letterpaper]{article}
\usepackage[pagenumbers]{cvpr}
\usepackage{booktabs}
\usepackage{multirow}
\newcounter{proposition}
\newenvironment{proposition}{\par\addvspace{4pt}\refstepcounter{proposition}\noindent\textbf{Proposition~\theproposition.}\ \itshape\ignorespaces}{\par\addvspace{4pt}}
\newcounter{corollary}
\newenvironment{corollary}{\par\addvspace{4pt}\refstepcounter{corollary}\noindent\textbf{Corollary~\thecorollary.}\ \itshape\ignorespaces}{\par\addvspace{4pt}}
\newenvironment{proof}{\par\noindent\textit{Proof.}\ \ignorespaces}{\hfill$\square$\par\addvspace{4pt}}
\definecolor{linkblue}{rgb}{0.21,0.49,0.74}
\usepackage[pagebackref,breaklinks,colorlinks,allcolors=linkblue]{hyperref}
\hypersetup{pdftitle={Judging the Robot Arena: Cheap Video-Language Models versus Human A/B Votes},pdfauthor={Soovadeep Bakshi, Apurba Bose}}

\title{Judging the Robot Arena: Cheap Video-Language Models versus Human A/B Votes}
\author{Soovadeep Bakshi\\
Independent researcher\\
{\tt\small soovadeep.bakshi@utexas.edu}
\and
Apurba Bose\\
Independent researcher
}

\begin{document}
\maketitle
\begin{abstract}
Crowd-sourced real-robot arenas rank generalist policies from human A/B votes, but each vote costs a robot session and a person's attention. We ask whether off-the-shelf video-language models (VLMs) can cast those votes, a hard test of fine-grained, multi-view robot video understanding. We judge all 3,879 public RoboArena sessions with a cheap VLM and compare four judges on random subsets. How the judge is asked matters most: scoring each attempt's progress in both viewing orders agrees with the evaluator on 77.5\% of decisive votes at \$0.00014 per session, 12.5 points above asking which attempt was better. A stronger judge reaches 86.8\%, and the cheap one comes within 1.4 points of it with four times the frames. People re-voting 250 sessions blind agree with the evaluator on 93\% of the sessions where they pick a side, against 85\% for the cheap judge and 90\% for the best one. A judge-only leaderboard reverses 6 of 36 pairs (Kendall's $\tau=0.67$), more than noise explains. Most reversals involve one policy, towards which the judge leans even within matched sessions; this lean is borderline once corrected for selection, and which closely ranked pairs it flips is not stable. Sending people the judge's least confident sessions halves the error of the policy scores when only 10\% of sessions get a human vote, but no hybrid reliably improves the ranking. Two short results explain why: noise keeps each pair's direction in expectation but a per-policy bias does not, and the judge--human correlation caps prediction-powered hybrids at about 1.5 times their human votes. Cheap judges can triage a robot arena; they cannot yet replace it.
\end{abstract}

\section{Introduction}
\label{sec:intro}

Generalist robot policies are now trained on many robots and tasks, so no fixed benchmark covers what they are meant to do. Real-robot arenas answer this by crowd-sourcing evaluation~\cite{atreya2025roboarena}: evaluators at many sites choose a task and a scene, run two anonymous policies one after the other, and say which did better. A Bradley--Terry model~\cite{bradley1952rank} then turns the votes into a leaderboard, as Chatbot Arena does for language models~\cite{chiang2024chatbot}. The price is human time. Each vote needs a robot, a reset and an evaluator who watches two rollouts, so a robot arena collects thousands of votes where a chat arena collects millions.

Video-language models (VLMs) can already describe and score robot videos~\cite{lee2026roboreward,liang2026robometer}, and VLM scorers have been used to rank policies on simulated or generated rollouts~\cite{jangir2025robotarena,jeon2026roboworld,wang2026r2seval}. Whether they can stand in for the person in a \emph{real} arena, vote by vote, has not been measured. It is a hard video-understanding problem: the judge must follow small objects through grasps and occlusions over a 40\,s clip, credit partial progress, and compare two attempts recorded minutes apart, from a room camera and a wrist camera. The question matters in both directions: a judge that agrees with people could cut the cost of evaluation, and a judge that disagrees in systematic ways could quietly reshape a leaderboard that the field uses to compare its policies.

We use the public RoboArena release, 3,879 real-robot sessions with the human preference, per-rollout partial-success scores and two camera views. We judge every session with a cheap commercial VLM and compare four judges on random subsets of 1,000 and 250 sessions. Our contributions are:
\begin{itemize}
\item A vote-level comparison of VLM judges with real-robot arena evaluators, over four judges, two camera setups and both viewing orders, with a blind human re-vote of 250 sessions as a reference (\cref{sec:agree}).
\item Findings on how VLMs judge robot video. Scoring each attempt's progress and averaging over both orders beats asking for a preference by 12.5 points; temporal evidence matters, with four times as many frames adding 5 points; reasoning across the external and egocentric wrist views helps beyond the extra frames; and the cheapest judge we tried beats two pricier ones.
\item A leaderboard analysis that relates where the judge disagrees with people to how fragile the human ranking is to dropping a few votes~\cite{broderick2020amip,huang2025dropping} (\cref{sec:board}).
\item A test of hybrid arenas at a fixed human budget. Sending people the judge's least confident sessions halves the error of the policy scores when only 10\% of sessions get a human vote, but neither this nor prediction-powered inference reliably improves the ranking over the human votes alone (\cref{sec:hybrid}).
\item Short results that explain these findings. Agreement with a noisy evaluator keeps the judges' order (\cref{prop:noisy}). Policy-blind errors keep every pair's direction, while a per-policy bias reverses the pairs whose human margin is smaller than the bias; the judge's reversals exceed what such noise would cause (\cref{prop:bias}). The judge--human correlation caps a prediction-powered hybrid at about 1.5 times its human votes, in score error and in Kendall's $\tau$, or 1.75 when choosing whom to ask (\cref{prop:ppi,cor:tau,prop:active}). A frame-averaging model explains why more frames help less and less.
\end{itemize}
The whole study, about 36,800 judge calls, cost about \$10 in API fees. We will release the judge outputs and analysis code.

\section{Related work}
\label{sec:related}

\paragraph{Evaluating generalist robot policies.}
Real-robot evaluation is slow and hard to compare across labs. RoboArena~\cite{atreya2025roboarena} crowd-sources it as pairwise votes on the DROID platform~\cite{khazatsky2024droid}, ranked with a Bradley--Terry model~\cite{bradley1952rank} (\cref{sec:setup}). AutoEval~\cite{zhou2025autoeval} removes the human from the loop with learned success detectors and resets, but only for fixed task setups. A second line replaces the real robot: world models~\cite{li2025worldeval,guo2025ctrlworld,jeon2026roboworld} or real-to-sim reconstruction~\cite{jangir2025robotarena,wang2026r2seval} generate rollouts that a VLM or human then scores. RoboWorld~\cite{jeon2026roboworld} reports that its VLM scorer reproduces the RoboArena leaderboard, but on simulated rollouts and at the level of whole rankings. We keep the real rollouts and the real votes, and ask how often a judge agrees with the person who watched the robot.

\paragraph{VLMs as robot judges and reward models.}
Vision-language reward models such as RoboReward~\cite{lee2026roboreward} and Robometer~\cite{liang2026robometer} score progress or success from video. Recent stress tests show that judges lean towards ``success'' when evidence is ambiguous~\cite{navasardyan2026failbench} and change their verdicts when the instruction is reworded~\cite{jeung2026robormbench}. These studies judge single episodes against a success label; robot arenas instead need a pairwise verdict between two different rollouts, which is the setting we study. Their scores could enter our protocol in the same way; we test general-purpose VLMs.

\paragraph{LLM judges, their biases, and hybrid evaluation.}
LLM judges agree with crowd preferences on chat~\cite{zheng2023judging} but favour the answer shown first~\cite{wang2023fair,zheng2023judging}. Escalating uncertain cases to humans with guarantees~\cite{jung2024trust}, prediction-powered inference~\cite{angelopoulos2023ppi} and prediction-powered ranking~\cite{chatzi2024prediction} combine a few human labels with many model labels; K-Sort Eval~\cite{li2026ksort} corrects a VLM judge with arena votes for image and video generation. We test confidence routing and prediction-powered fitting, including its active variant~\cite{zrnic2024active}, on real-robot video.

\paragraph{How fragile is an arena leaderboard?}
Dropping a small, well-chosen set of data points can overturn a statistical conclusion~\cite{broderick2020amip}. For Chatbot Arena~\cite{chiang2024chatbot}, removing a tiny fraction of votes, or adding and flipping a few matches, changes the top-ranked model~\cite{huang2025dropping,oyarhoseini2026unified}. These analyses cover language, vision and sports arenas, not robot arenas, where votes are orders of magnitude scarcer.

\section{Data and judges}
\label{sec:setup}

\paragraph{Arena data.}
We use the public RoboArena data release of 17 July 2026 (MIT licence). It holds 3,884 evaluation sessions recorded between April 2025 and July 2026 at more than a dozen sites, of which 3,879 contain two policy rollouts. In each session an evaluator picks a task and scene, runs two anonymous policies one after the other on a DROID robot~\cite{khazatsky2024droid}, and records which policy did better (A, B or tie), a partial-success score in $[0,1]$ for each rollout, and free-text feedback. 14\% of sessions are ties. Twenty policies appear, but only nine have at least 100 sessions; these nine, which include the $\pi_0$, $\pi_0$-FAST and $\pi_{0.5}$ families~\cite{black2024pi0,pertsch2025fast,pi2025pi05}, form the leaderboard we analyse, with 3,137 decisive votes among them. One site contributes 59\% of these votes (57\% of the 3,666 leaderboard sessions, ties included). Each rollout comes with an external and a wrist camera video at $512\times288$ pixels and 10 frames per second, 40\,s long.

\paragraph{Judges.}
We query four off-the-shelf VLMs through one API at temperature 0: Qwen3.7 Flash, Gemma 4 26B-A4B, Gemini 3.1 Flash Lite, and Gemini 3.8 Flash as a stronger reference, which we run with minimal reasoning because its endpoint cannot disable it. None is tuned for robotics. Per call they cost between \$0.00005 and \$0.005 (Table~\ref{tab:agree}). Qwen3.7 Flash judges every session. The other judges, and the frame-count study, use uniform random subsets of the sessions between the nine leaderboard policies, drawn with fixed seeds before any judge was run on them and never chosen from judge outputs: Gemma 4 and Gemini 3.1 Flash Lite judge 1,000 sessions, and Gemini 3.8 Flash judges 250 of these.

\paragraph{Protocol.}
Each prompt states the setting, gives the task instruction, and shows frames in time order from attempt 1 and then attempt 2, resized to $384\times216$. In the \emph{external} view each attempt contributes 8 evenly spaced external-camera frames; in the \emph{external + wrist} view it contributes 6 external and 6 wrist frames. The judge returns JSON with a progress score from 0 to 100 for each attempt and a verdict (1, 2 or tie). Every session is judged twice, once in each order, and gives two votes. The \emph{direct} vote is the verdict when both orders agree and a tie otherwise. The \emph{progress} vote is the sign of the progress difference averaged over both orders. This score-then-compare protocol mirrors how the human evaluators work: their own partial-success scores pick the same winner as their vote in 99.7\% of decisive sessions.

\paragraph{Metrics.}
Agreement is the fraction of sessions with a human winner in which the judge picks the same policy; a judge tie counts as a disagreement. The evaluator's vote is our reference, not ground truth: agreement measures how often a judge matches the preference of the person who ran the session, not task success. As a reference we use the \emph{leaderboard prior}, which always picks the policy ranked higher by the human Bradley--Terry fit on all votes; it is optimistic, since it has seen the votes it is scored on. Position bias is the share of decisive verdicts that pick the attempt shown first. Leaderboards are compared with Kendall's $\tau$ over the nine policies. Intervals resample sessions; resampling whole sites instead, since one site holds most votes, widens the interval for the 77.5\% headline to 75.9 to 80.9 and leaves the gains from progress votes (10.4 to 13.7 points) and from the wrist camera (2.0 to 7.2) above zero.

\section{Do judges agree with the evaluator?}
\label{sec:agree}

\begin{figure*}[t]
\centering
\includegraphics[width=\textwidth]{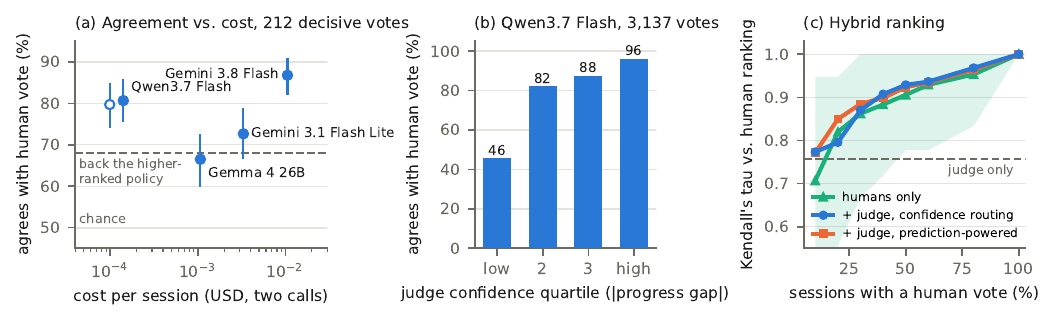}
\caption{(a) Agreement with human votes against cost per session on 250 sessions (bars: 95\% bootstrap intervals; open marker: external camera only). The dashed line always backs the policy the human leaderboard ranks higher. (b) Qwen3.7 Flash on all decisive votes, by quarter of its progress gap. (c) Kendall's $\tau$ with the human ranking against the share of sessions with a human vote (mean over 200 resamples; band: 95\% interval for humans only; dashed: judge alone, 0.76 averaged over resamples, 0.67 on the full data); adding judge votes stays within the noise of human votes alone (\cref{sec:hybrid}).}
\label{fig:main}
\end{figure*}

\begin{table*}[t]
\centering
\small
\setlength{\tabcolsep}{6pt}
\caption{Agreement with human A/B votes. \emph{Direct}: the judge's own verdict, kept only when both viewing orders agree. \emph{Progress}: the sign of the progress-score gap averaged over both orders, with a bootstrap 95\% interval. \emph{1st}: share of decisive verdicts that pick the attempt shown first. \emph{Cons.}: verdict unchanged when the order is swapped. $\rho$: Spearman correlation of judge progress with the evaluator's partial-success score. Cost is per session (two calls).}
\label{tab:agree}
\begin{tabular}{@{}llccccr@{}}
\toprule
Judge & View & Direct & Progress [95\% CI] & 1st / Cons. & $\rho$ & \$/session\\
\midrule
\multicolumn{7}{@{}l}{\emph{250 sessions, 212 with a human winner; leaderboard prior 67.9\%}}\\
Gemini 3.8 Flash & ext.+wrist & 79.2 & \textbf{86.8} [82.1, 91.0] & 53 / 84 & 0.82 & 0.01055\\
Qwen3.7 Flash & ext.+wrist & 69.8 & \textbf{80.7} [75.5, 85.8] & 46 / 77 & 0.70 & 0.00014\\
Qwen3.7 Flash & ext. & 65.1 & \textbf{79.7} [74.1, 84.9] & 44 / 78 & 0.64 & 0.00010\\
Gemini 3.1 Flash Lite & ext.+wrist & 48.6 & \textbf{72.6} [66.5, 78.8] & 62 / 63 & 0.64 & 0.00331\\
Gemma 4 26B & ext.+wrist & 49.1 & \textbf{66.5} [59.9, 72.6] & 52 / 61 & 0.54 & 0.00107\\
\midrule
\multicolumn{7}{@{}l}{\emph{All 3,879 sessions, 3,327 with a human winner; leaderboard prior 66.0\%}}\\
Qwen3.7 Flash & ext.+wrist & 65.0 & \textbf{77.5} [76.0, 79.0] & 47 / 76 & 0.67 & 0.00014\\
Qwen3.7 Flash & ext. & 60.0 & \textbf{74.3} [72.9, 75.8] & 44 / 74 & 0.61 & 0.00010\\
\bottomrule
\end{tabular}
\end{table*}

\Cref{tab:agree} and \cref{fig:main}a compare the judges with the person who ran the session. Four results stand out.

\paragraph{Ask for progress, not a preference.}
Every judge agrees with people more often when we read its vote off its own progress scores than when we use its verdict. For Qwen3.7 Flash on all sessions the gain is 12.5 points (95\% interval 11.4 to 13.6). Direct verdicts suffer twice. Judges often call a tie, and they change their verdict when the order is swapped in 16\% to 39\% of sessions. Position bias differs between judges: Gemini 3.1 Flash Lite picks the attempt shown first in 62\% of its decisive verdicts, Qwen3.7 Flash in 44\% to 47\%. Averaging the progress scores over both orders cancels most of this.

\paragraph{Price does not order these judges.}
The cheapest judge, Qwen3.7 Flash at \$0.00014 per session, beats Gemini 3.1 Flash Lite and Gemma 4 26B, which cost 24 and 8 times more and land within a few points of the leaderboard prior. The same ordering holds on the 1,000-session subset: 77.6\% for Qwen3.7 Flash, against 68.0\% and 65.9\% and a prior of 65.4\%. Gemini 3.8 Flash is the best judge we tried at 86.8\%, 6.1 points above Qwen3.7 Flash on the same sessions (interval 0.9 to 11.3) for 75 times the price. A majority vote of all four judges reaches 83.0\%, below the best single judge. On the 250 sessions every pairwise difference between the four judges but one has a paired 95\% interval that excludes zero.

\paragraph{The wrist camera helps.}
Adding wrist frames raises Qwen3.7 Flash's agreement by 3.1 points over all sessions (interval 1.7 to 4.6), and the correlation between its progress scores and the evaluator's partial-success scores from 0.61 to 0.67. As this also raises the budget from 8 to 12 frames, we reran the judge on the 1,000-session subset with 12 external frames. These barely beat 8 (75.7\% against 75.2\%), while 6 external plus 6 wrist frames lift the correlation from 0.64 to 0.69 (paired interval of the difference 0.02 to 0.07) and agreement by 2.0 points ($-0.8$ to 4.8, within noise). The gain comes from the second view, not the extra frames: many tasks end with a small object in or near the gripper, which the external camera often sees poorly.

\paragraph{More frames help, and close most of the gap to the best judge.}
We reran Qwen3.7 Flash on the 1,000-session subset with 2, 3, 12 and 24 frames from each camera instead of 6. Agreement rises from 69.7\% at 2 frames to 74.8\%, 77.6\%, 80.5\% and 82.3\% at 3, 6, 12 and 24 frames (860 decisive votes). Going from 6 to 24 frames adds 4.8 points (interval 2.2 to 7.6) and raises the cost to \$0.00051 per session. On the 250-session subset, Qwen3.7 Flash with 24 frames agrees on 85.4\%, 1.4 points below Gemini 3.8 Flash with 6 frames (interval $-3.3$ to 6.6), at a twentieth of its price. The stronger judge may also gain from more frames; we did not test it. A simple model explains the diminishing returns. If the judge's progress gap from $k$ frames per attempt is the session's margin plus an error of variance $A$ that more frames cannot fix and frame noise of variance $B/k$, then agreement, with judge ties counting half, is $\mathbb{E}_s\,\Phi\bigl((a_0+d_s)/\sqrt{A+B/k}\bigr)$, where $d_s$ is the evaluator's own score gap and $a_0$ an offset. With three parameters it matches the five frame counts within one point and, at 6+6 frames, the four closeness bins within about three. Its limit for unlimited frames is 86.1\% (83.7 to 88.6), one point above 24+24 frames (85.1\% with ties as half). With external frames only, the limit is 3.1 points lower (1.0 to 5.2): the wrist view removes error that more frames of one view cannot.

\paragraph{Confidence tracks agreement.}
The size of the judge's progress gap says how far to trust its vote (\cref{fig:main}b). In the most confident quarter of sessions Qwen3.7 Flash agrees with the evaluator 96\% of the time. In the least confident quarter it agrees only 46\% of the time, because 11\% of all its progress votes are exact ties. Agreement is similar across the four largest sites (76\% to 77\%) and ranges from 66\% to 89\% at smaller ones.

\begin{figure*}[t]
\centering
\includegraphics[width=\textwidth]{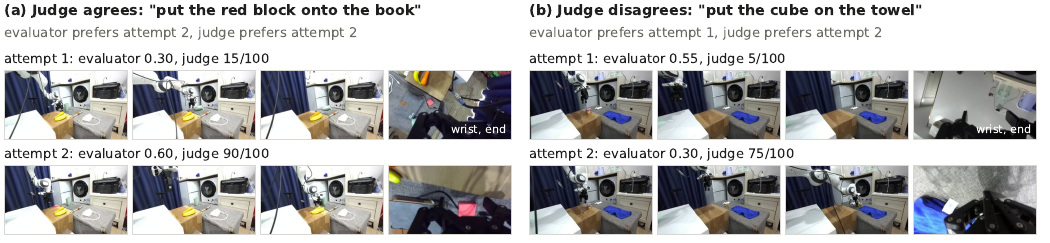}
\caption{Two sessions from one site, with a sample of the frames the judge sees (external camera at start, middle and end; wrist camera at the end; the judge gets six from each). Scores: the evaluator's partial-success score and Qwen3.7 Flash's progress score, averaged over both orders. (a) A confident vote with the evaluator. (b) A confident vote against it, for \texttt{paligemma\_diffusion\_droid}, the policy the judge overrates (\cref{sec:board}).}
\label{fig:examples}
\end{figure*}

\paragraph{Disagreements are close calls.}
The judge disagrees mostly where the evaluator also found the two attempts close (\cref{tab:where}). When the evaluator's own partial-success scores differ by less than 0.1, as in a fifth of decisive votes, the judge agrees on only 56.8\% of them; when they differ by 0.6 or more, it agrees on 94.0\%. On the 552 sessions that the evaluator called a tie, the judge's median progress gap is 7.5 points, against 30 on decisive sessions, and it calls an exact tie on 29\% of them, against 8\%. The kind of task matters little: agreement stays between 75\% and 79\% for pick-and-place, articulated objects, and deformable objects and tools. \Cref{fig:examples} shows two sessions on which the judge is confident, once with the evaluator and once against.

\begin{table}[t]
\centering
\footnotesize
\setlength{\tabcolsep}{2.0pt}
\caption{A second human vote. Two people re-voted 250 sessions blind from video (255 votes on the 212 sessions with an evaluator winner). \emph{Half}: agreement with the original evaluator, counting a person's ``about the same'' and a judge's exact tie as half right; the person's 95\% interval is 80.2 to 87.9. \emph{Strict}: such answers count as wrong. \emph{Clear calls}: the 163 sessions where every re-voter picked a side, strict agreement (person: 89.0 to 96.6). $\Delta$: paired difference with the person (on clear calls with a 95\% bootstrap interval over sessions; on all sessions the intervals are about $\pm$5 points; Gemini 3.8 Flash's touches zero; Gemma 4 26B's lies below zero). Judges use the progress vote in both orders; 6+6 is the number of external + wrist frames per attempt.}
\label{tab:revote}
\begin{tabular}{@{}lccccc@{}}
\toprule
 & \multicolumn{3}{c}{All 212 sessions} & \multicolumn{2}{c}{Clear calls}\\
\cmidrule(lr){2-4}\cmidrule(l){5-6}
Voter & Half & $\Delta$ & Strict & Strict & $\Delta$\\
\midrule
Second person & 84.2 & -- & 74.1 & 92.9 & --\\
\midrule
Qwen3.7 Flash, 6+6 & 83.0 & $-$1.2 & 80.7 & 85.3 & $-$7.7 {\scriptsize[$-$13.5, $-$2.5]}\\
Qwen3.7 Flash, 24+24 & 86.8 & +2.6 & 85.4 & 87.7 & $-$5.2 {\scriptsize[$-$10.4, $-$0.3]}\\
Gemini 3.8 Flash, 6+6 & 88.7 & +4.5 & 86.8 & 89.6 & $-$3.4 {\scriptsize[$-$8.0, +1.2]}\\
Gemini 3.1 Fl. Lite, 6+6 & 81.6 & $-$2.6 & 72.6 & 76.7 & $-$16.3 {\scriptsize[$-$22.7, $-$10.1]}\\
Gemma 4 26B, 6+6 & 74.1 & $-$10.1 & 66.5 & 70.6 & $-$22.4 {\scriptsize[$-$29.4, $-$15.6]}\\
\bottomrule
\end{tabular}
\end{table}

\paragraph{A second human vote.}
Each session has a single evaluator, so the disagreement above mixes judge errors with human noise. To separate them, the two authors re-voted every session of the 250-session subset, blind and from video. Each video plays the two attempts side by side, room camera above wrist camera, with the task instruction and no policy names, in a random left--right order; the voter answers left, right, or ``about the same''. One author voted on 200 sessions, in two rounds of 100, and the other on 100, with 50 shared; both chose to watch at four times real speed (median 12\,s per session). On the 212 sessions with an evaluator winner, the re-voters answered ``about the same'' in 54 of 255 votes. When they picked a side they agreed with the evaluator in 187 of 201 votes (93\%; 92\% in the first round and 94\% in the second), and on the 29 shared sessions where both picked a side they agreed with each other on 28. Their ``about the same'' answers fall on close calls: the evaluator's own score gap has a median of 0.15 there, against 0.35 elsewhere. Counting ``about the same'' as half right, a second person agrees with the evaluator on 84.2\% of these sessions, about as often as Qwen3.7 Flash (83.0\%) and less often than Gemini 3.8 Flash (88.7\%; difference 4.5, interval 0.0 to 8.7; \cref{tab:revote}). The tie hides two different behaviours: people decline to choose on close calls, while the judge always commits. On the 163 sessions where every re-voter picked a side, people agree with the evaluator on 92.9\%, ahead of Qwen3.7 Flash with 6+6 frames by 7.7 points (interval 2.5 to 13.5) and with 24+24 frames by 5.2 (0.3 to 10.4), while Gemini 3.8 Flash is within noise of them (3.4 behind, $-1.2$ to 8.0). So on clear calls our two re-voters, watching at four times speed, beat the cheap judge and match the best one. The evaluator is not ground truth either, but its noise hides little of the judges' gap.

\begin{proposition}\label{prop:noisy}
If, on a set of sessions, the evaluator's vote differs from the true preference with chance $e<\tfrac12$, independently of the judge's vote given the true preference, a judge that is right with chance $\alpha$ agrees with the evaluator with chance $e+(1-2e)\alpha$. Agreement thus orders judges as accuracy does, shrinks their differences by $1-2e$, and is at most $1-e$ even for a perfect judge.
\end{proposition}
\begin{proof}
They agree when both are right or both are wrong: $(1-e)\alpha+e(1-\alpha)$.
\end{proof}

A re-voter who errs as often as the evaluator, independently, agrees with it with chance $1-2e(1-e)$, so the people's 92.9\% on clear calls gives $e=3.7\%$ (1.9 to 6.0); a re-voter who never erred would give $e=7.1\%$. Against the true preference, Qwen3.7 Flash with 6+6 frames is then right on 88\% to 91\% of clear calls, Gemini 3.8 Flash on 93\% to 96\%, and a person, in the first reading, on 96\%. When Qwen3.7 Flash contradicts the evaluator, the re-voters side with the evaluator in 18 of 42 votes, answer ``about the same'' in 15, and side with the judge in 9: fewer than half of its disagreements look like judge mistakes, and the rest are close calls or possible evaluator errors.

\section{From votes to a leaderboard}
\label{sec:board}

\begin{table}[t]
\centering
\footnotesize
\setlength{\tabcolsep}{3.2pt}
\caption{The RoboArena leaderboard from 3,137 decisive human votes (H) and from Qwen3.7 Flash progress votes on all 3,666 sessions among the nine policies (J). Policy names omit the suffix \texttt{\_droid}. \emph{Win}: share of its decisive sessions the policy won, by human votes / by judge votes. \emph{Swap}: fewest human votes whose removal puts the policy below the next one (influence-guided removal, checked by refitting). \emph{Lean}: the judge's offset towards the policy at the same evaluator scores in matched sessions (log-odds against the mean of the seven middle policies, \cref{sec:board}); $^*$: pointwise 95\% interval excludes zero; $^\dagger$: so does the simultaneous interval over all nine. Kendall's $\tau$ between H and J is 0.67; resampling the human votes gives 0.91 [0.78, 1.00].}
\label{tab:board}
\begin{tabular}{@{}rlrcrr@{}}
\toprule
H & Policy & J & Win (\%) & Swap & Lean\\
\midrule
1 & \texttt{dreaming\_zebra} & 1 & 70 / 73 & 39 & +0.47$^*$\\
2 & \texttt{pi05} & 4 & 63 / 56 & 27 & $-$0.21$^*$\\
3 & \texttt{pi0\_fast} & 3 & 60 / 57 & 30 & $-$0.04\\
4 & \texttt{paligemma\_vq} & 6 & 57 / 56 & 15 & $-$0.02\\
5 & \texttt{paligemma\_fast\_specialist} & 5 & 56 / 56 & 1 & +0.09\\
6 & \texttt{paligemma\_diffusion} & 2 & 53 / 57 & 16 & +0.25$^*$\\
7 & \texttt{paligemma\_fast} & 7 & 53 / 52 & 74 & $-$0.04\\
8 & \texttt{pi0} & 8 & 45 / 47 & 399 & $-$0.03\\
9 & \texttt{paligemma\_binning} & 9 & 3 / 3 & -- & $-$2.21$^\dagger$\\
\bottomrule
\end{tabular}
\end{table}

A judge can agree with most votes and still reorder a leaderboard, if its errors pile up on particular policies. We therefore fit Bradley--Terry scores to the nine leaderboard policies twice: once from the 3,137 decisive human votes, and once from Qwen3.7 Flash's progress votes on all 3,666 sessions among them (\cref{tab:board}).

\paragraph{How fragile is the human ranking?}
To measure this, we drop the human votes that most support one policy over another, in order of their estimated influence~\cite{broderick2020amip,huang2025dropping}, and refit until the order swaps. The top policy survives the removal of 38 such votes and swaps at 39, which is 1.2\% of all votes. For Chatbot Arena, dropping 0.003\% of votes can change the top model~\cite{huang2025dropping}. The middle of the robot leaderboard is much less settled. Ranks 5 and 6 swap after removing a single vote, three of the eight neighbouring pairs swap after 16 votes or fewer, and resampling all votes with replacement gives a ranking whose Kendall's $\tau$ with the original averages only 0.91.

\paragraph{Where the judge disagrees.}
The judge-built ranking keeps the top policy and the bottom three, but reverses 6 of the 36 policy pairs ($\tau=0.67$). Four of the six reversals involve one policy, \texttt{paligemma\_diffusion\_droid}, which the judge moves from 6th to 2nd. A fifth puts \texttt{pi0\_fast\_droid} above \texttt{pi05\_droid}, which the judge under-credits (Win in \cref{tab:board}). The reversed pairs are also the fragile ones. The median number of human votes needed to swap a reversed pair is 21, against 78.5 for pairs the judge orders correctly. So a judge-only leaderboard is wrong mostly where the human leaderboard is itself uncertain, plus one systematic error that a few human votes would expose.

\paragraph{Noise or bias?}
Whether judge errors reorder a leaderboard depends on whether they depend on which policies play. Write $q_{ij}$ and $p_{ij}$ for the chances that the human and the judge vote for policy $i$ in a session between $i$ and $j$, with $q_{ij}=\sigma(\theta_i-\theta_j)$ for human scores $\theta$.

\begin{proposition}\label{prop:bias}
In the limit of many votes:
(a) If the judge contradicts the human vote with chance $e_{ij}<\tfrac12$ whichever policy the human chose, then $p_{ij}-\tfrac12=(1-2e_{ij})(q_{ij}-\tfrac12)$, so every pair keeps its direction.
(b) If moreover $e_{ij}=e$ for all pairs and every pair of the $K$ policies meets equally often, the judge's Bradley--Terry ranking is the human one.
(c) If instead $p_{ij}=\sigma\bigl(c(\theta_i-\theta_j)+\beta_i-\beta_j\bigr)$ with $c>0$, the judge's scores are $c\theta+\beta$, and a pair with $\theta_i>\theta_j$ is reversed if and only if $\beta_j-\beta_i>c(\theta_i-\theta_j)$.
\end{proposition}
\noindent Proofs of this and later results are in \cref{sec:proofs}.

So noise reorders the leaderboard only through sampling and, when error rates or match counts are uneven, by pulling a policy whose matches are judged more noisily towards the middle; a per-policy bias reverses exactly the pairs whose human margin is smaller than the bias between them. Those are the pairs that few removed votes can swap, and the reversals gather on the policies with the largest $|\beta|$, as in \cref{tab:board}. RoboArena is far from the balanced, uniform case of (b), so we check which explanation fits by simulation on the real sessions. A \emph{policy-blind} judge keeps each decisive human vote but flips it at the real judge's error rate for its closeness bin (34\%, 17\%, 10\% and 4\% as the evaluator's score gap grows past 0.1, 0.3 and 0.6, counting only sessions where the judge picks a side), breaks each human tie with a fair coin, and is fitted like the real judge. Over 500 draws its $\tau$ averages 0.89 (95\% range 0.72 to 1.0), and only 0.6\% of draws fall as low as the real judge's 0.67. Letting the error rate and the tie-breaking lean also depend on the site, or on the task type, changes nothing (mean 0.89 to 0.90, $p=0.004$). Regressing the judge's scores on the human ones gives $c=0.97$, with the largest biases on \texttt{pi05\_droid} ($\beta=-0.26$) and \texttt{paligemma\_diffusion\_droid} ($+0.15$). Much of this bias enters through the 378 sessions that the evaluator called a tie and the judge did not: the judge gives \texttt{pi0\_droid} 59\% of its 116 tied sessions and \texttt{paligemma\_diffusion\_droid} 58\% of 98, but \texttt{pi05\_droid} only 40\% of 84. Fitted without those sessions, the judge's leaderboard reaches $\tau=0.83$, well inside the range of a policy-blind judge on the same sessions (0.78 to 1.0). Where the evaluator saw a winner, the judge's errors look like noise; its bias lives in the calls a person would leave even.

\paragraph{Is the bias about the policies?}
Both policies in a session share its task, scene, site and evaluator, so these could matter only through where each policy tends to be evaluated, which the simulations above do not support. A matched-session regression tests the policies directly: the judge's vote is modelled from the evaluator's own score gap, with a separate curve for each site group and task type, plus one offset per policy. Against the average of the seven middle policies, the judge backs \texttt{paligemma\_diffusion\_droid} by 0.25 log-odds more at the same evaluator scores (95\% interval 0.10 to 0.43, 500 resamples of sessions within sites), by similar amounts at the largest site (0.29) and at the others (0.21). Its lean against \texttt{pi05\_droid} is weaker ($-0.21$, interval $-0.42$ to $-0.03$, which only just excludes zero) and comes from the largest site ($-0.38$ there, $-0.03$ elsewhere). Since we single out these policies after looking, \cref{tab:board} lists all nine offsets, and simultaneous intervals from the resampled maximum correct for the choice. Among the seven middle policies, a joint test of no policy-specific lean gives $p=0.04$; \texttt{paligemma\_diffusion\_droid} is the most favoured in 88\% of resamples, with corrected interval 0.01 to 0.48 ($-0.01$ to 0.50 over all nine), so its lean is borderline rather than firm. The lean against \texttt{pi05\_droid} does not survive the correction ($-0.48$ to 0.06). The top and bottom policies lean too, but they top and trail both leaderboards. Leaving out any one of the five largest sites keeps the pattern ($\tau$ from 0.72 to 0.78; details in \cref{sec:sites}). When sessions are resampled within sites, or whole sites are resampled, both Bradley--Terry biases stay clear of zero pointwise, but each single reversal recurs in only 35\% to 67\% of resamples, and the human order of the closest reversed pair flips in about half of them. The sign of the bias is stable; which neighbouring pairs it happens to flip is not.

\section{A hybrid arena}
\label{sec:hybrid}

\begin{table}[t]
\centering
\footnotesize
\setlength{\tabcolsep}{3.0pt}
\caption{Hybrid rankings at a fixed human budget, the share of sessions that get a human vote. Each entry is the mean over 200 bootstrap resamples of the 3,666 leaderboard sessions; the reference in each resample is the Bradley--Terry fit to all of its human votes. $\tau$: Kendall's $\tau$ with the reference. RMSE: error of the nine Bradley--Terry scores (log-odds). $^\dagger$: the paired 95\% interval of the difference with \emph{humans only} excludes zero. The judge alone averages $\tau=0.76$ and RMSE 0.26 over these resamples (0.67 and 0.24 on the full data, \cref{sec:board}).}
\label{tab:hybrid}
\begin{tabular}{@{}lcccccc@{}}
\toprule
 & \multicolumn{3}{c}{$\tau$ $\uparrow$} & \multicolumn{3}{c}{RMSE $\downarrow$}\\
\cmidrule(lr){2-4}\cmidrule(l){5-7}
Human budget & 10\% & 20\% & 40\% & 10\% & 20\% & 40\%\\
\midrule
Humans only & .71 & .82 & .88 & 0.33 & 0.22 & 0.12\\
\multicolumn{7}{@{}l}{\emph{Humans + judge}}\\
\quad confidence routing & .77 & .80 & .91 & 0.16$^\dagger$ & 0.13 & 0.09\\
\quad prediction-powered, $\lambda{=}1$ & .73 & .83 & .89 & 0.55 & 0.23 & 0.13\\
\quad prediction-powered, $\lambda{=}\tfrac12$ & .77 & .85 & .90 & 0.30 & 0.17 & 0.10\\
\quad active prediction-powered & .71 & .79 & .88 & 0.58 & 0.26 & 0.14\\
\bottomrule
\end{tabular}
\end{table}

\Cref{fig:main}b suggests a division of labour: let the judge decide the sessions it is sure about and send the rest to people. We test whether judge votes can stand in for some of the human votes at a fixed \emph{human budget} $f$, the share of sessions that receive a human vote, and compare four ways of using the judge with simply fitting the human votes alone (\emph{humans only}, a random $f$ of sessions).

\paragraph{Methods.}
\emph{Confidence routing} gives the human vote to the $f$ of sessions with the smallest progress gap and uses the judge's vote everywhere else. Routing uses only the judge's output, but whatever bias the judge has on the remaining sessions stays in the fit. \emph{Prediction-powered} Bradley--Terry~\cite{angelopoulos2023ppi,chatzi2024prediction} corrects that bias with a random human subset $\mathcal{L}$. It minimises
\begin{equation}
\lambda\sum_{i}\ell(\theta;\hat{j}_i)+\sum_{i\in\mathcal{L}}\frac{1}{\pi_i}\bigl[\ell(\theta;h_i)-\lambda\,\ell(\theta;\hat{j}_i)\bigr],
\end{equation}
where $\ell$ is the Bradley--Terry log-loss of one vote, $\hat{j}_i$ the judge's vote (a judge tie counts as $\tfrac12$), $h_i$ the human vote (a human tie carries no weight), and $\pi_i=f$. The second sum estimates and removes the judge's bias, so for any $\lambda$ the fit targets the human ranking; $\lambda$ trades how much the judge is trusted against variance, and we report $\lambda=1$ and $\lambda=\tfrac12$. \emph{Active} prediction-powered fitting~\cite{zrnic2024active} instead sends session $i$ to a human with a probability $\pi_i\propto 1/(1+|\Delta_i|/10)$ that grows as the judge's progress gap $\Delta_i$ shrinks, scaled to the same expected budget, with $\lambda=1$. All fits share a weak ridge prior. We draw 200 bootstrap resamples of the 3,666 leaderboard sessions; in each, the reference is the fit to all of its human votes, and we report Kendall's $\tau$ with the reference and the error of the nine Bradley--Terry scores (\cref{tab:hybrid}, \cref{fig:main}c).

\paragraph{The judge sharpens scores, not rankings.}
No method reliably beats the human votes alone on $\tau$. With 40\% of sessions judged by people, confidence routing averages 0.91 against 0.88 for humans only, but the paired 95\% interval of the difference runs from $-0.17$ to $+0.22$. The judge does help the scores themselves when human votes are scarce. With 10\% of sessions judged by people, confidence routing halves the error of the Bradley--Terry scores, from 0.33 to 0.16 (interval of the difference $-0.34$ to $-0.03$), and also beats the judge alone (0.26). The prediction-powered fits do no better than humans only: trusting the judge less ($\lambda=\tfrac12$) helps a little, and active sampling does not help. What limits every hybrid here is the reference itself: with nine policies one pair moves $\tau$ by 0.06, and resampling the human votes alone gives only 0.91 (0.78 to 1.00, \cref{sec:board}), so $\tau$ is too coarse to separate the hybrids and the score error is the finer test.

\paragraph{A ceiling for prediction-powered hybrids.}
How much a prediction-powered fit can gain is set by how well judge votes predict human ones. \Cref{prop:ppi} is the known variance of prediction-powered estimates~\cite{angelopoulos2023ppi,angelopoulos2026ppipp}, written for arena votes; \cref{cor:tau} carries it from scores to the ranking.

\begin{proposition}\label{prop:ppi}
Estimate the mean of the human vote $h$ from $n$ sessions with a human vote and $N$ other sessions with only a judge vote $\hat{j}$, where $h$ and $\hat{j}$ on the same session have correlation $\rho$. Among the estimates $\lambda\,\bar{\hat{j}}_N+\overline{(h-\lambda\hat{j})}_n$, the best has the variance of the human-only mean of $n/(1-\frac{N}{N+n}\rho^2)$ votes. A prediction-powered hybrid is thus worth at most $1/(1-\rho^2)$ times its human votes.
\end{proposition}

\begin{corollary}\label{cor:tau}
For a Bradley--Terry fit, let $\rho_a$ be the correlation between each session's human and judge terms in the score equations, projected on the contrast $a$ between two policies, and $\rho^\star=\max_a|\rho_a|$. Asymptotically, a prediction-powered fit with $n$ human votes estimates each contrast with at least the variance of the human-only fit with $n/(1-\rho_a^2)$ votes, and its expected Kendall's $\tau$ with the true ranking is at most that of the human-only fit with $n/(1-\rho^{\star2})$ votes.
\end{corollary}
Here the 36 per-contrast correlations, one for each pair of policies, run from 0.40 to 0.57 (median 0.52), below the 0.68 correlation of the votes within each policy pair, since human ties and the judge's bias add judge terms with no human counterpart. With 10\% of sessions judged by people, a prediction-powered fit is therefore worth at most human votes on 14.7\% of sessions ($1.47\times$; $1.68\times$ at the top of the 95\% interval for $\rho^\star$, 0.55 to 0.64). Over 500 resamples, humans only at that budget reach $\tau=0.76$ (95\% range 0.47 to 0.94) and RMSE 0.26, against 0.71 and 0.33 at 10\%. The best prediction-powered fit ($\lambda=\tfrac12$: $\tau=0.77$, RMSE 0.30, \cref{tab:hybrid}) sits at this ceiling within simulation noise, and the gain the ceiling allows is much smaller than the spread between resamples, which is why none of the hybrids reliably helps. Choosing whom to ask raises the ceiling only modestly.

\begin{proposition}\label{prop:active}
In the setting of \cref{prop:ppi} with $N\gg n$, let strata $c$ of a signal known in advance, such as the judge's confidence, have shares $W_c$, and let $\sigma_c^2=\mathrm{Var}(h\mid c)(1-\rho_c^2)$, with $\rho_c$ the correlation of $h$ and $\hat{j}$ within $c$. A stratified prediction-powered estimate with $n_c$ human votes and its own $\lambda_c$ in stratum $c$ has variance at least $(\sum_c W_c\sigma_c)^2/n$, reached at $n_c\propto W_c\sigma_c$, so choosing whom to ask by $c$ is worth at most $\mathrm{Var}(h)/(\sum_c W_c\sigma_c)^2$ times the human votes.
\end{proposition}

Per contrast as in \cref{cor:tau}, with the judge's confidence in quartiles (\cref{fig:main}b), the best design is worth at most 1.75 times its human votes (2.79 at the top of its 95\% interval; 1.89 with deciles), against 1.47 with uniform sampling. Our $\lambda=1$ designs fall well short: their inverse-probability variance gives multipliers near 1.03 with uniform sampling and below 1 for every contrast with confidence-weighted sampling, which is why active fitting did no better than humans only. Confidence routing is not bound by \cref{prop:ppi}, because it keeps the judge's bias; it trades that bias for variance and reaches RMSE 0.16, below the ceiling, with a ranking that is no better. Doubling the human budget would need $\rho^\star\ge0.71$, and quadrupling it $\rho^\star\ge0.87$; since the vote correlation is about $2a-1$ at agreement $a$, that takes judges agreeing with people on well over 85\% and 93\% of decisive sessions. Judging every session in the arena with Qwen3.7 Flash costs \$0.53, so the cost of any hybrid is set by the human votes it keeps.

\section{Limitations and conclusion}
\label{sec:concl}

\paragraph{Limitations.}
We study one arena, on one robot platform, with nine policies, so the numbers may not carry over to other robots, tasks or arenas. The human vote is our reference, but each session has a single evaluator. Our re-vote suggests that much of the remaining disagreement is close calls that a second person cannot settle either, but it has two voters, both authors, on 250 sessions, watching video at four times speed; a panel of independent raters per session would give a firmer reference. Our main runs show 8 or 12 frames of each 40\,s attempt, which can miss brief events such as a slip or a regrasp. We tuned no prompt. A repeat run and two reworded prompts move the cheap judge's agreement by at most 1.6 points but change 9\% to 15\% of its votes, mostly close calls (\cref{sec:robust}); hosted models also change over time, which is why we will release every judge output. Finally, the hybrid saves human judgments, not robot time: in RoboArena the evaluator also runs and resets the robot. The saving is largest where rollouts are collected without a person judging them, as in autonomous evaluation cells~\cite{zhou2025autoeval} or generated rollouts~\cite{li2025worldeval,guo2025ctrlworld}.

\paragraph{Data.}
We use only the public RoboArena release (MIT licence), drop its evaluator identifiers when loading it, and report results only in aggregate. Apart from the authors' own re-votes we collected no data from people, so this secondary analysis was not submitted to an institutional review board.

\paragraph{Conclusion.}
Cheap video-language models can already cast many of the votes in a real-robot arena: scoring each attempt's progress in both orders, a judge costing a fraction of a cent per session matches the evaluator's preference (not task success) on 77.5\% of votes, and a stronger one on 86.8\%. People who pick a side do better than the cheap judge, and the evaluator's own noise hides little of the gap. The judge's errors gather on close calls, on human ties, and on one policy, though that lean is borderline after correcting for selection. Mixing in judge votes sharpens scores when human votes are scarce but does not reliably fix the ranking, and the judge--human correlation bounds what any unbiased mix can gain, even one that chooses whom to ask. Judges are thus triage, not replacement: use them to flag close calls and suspect policies, keep human votes for the ranking, and report how fragile each pair is. A real arena is also a demanding test of video understanding, where how a model is asked, how many frames it sees and which views it combines matter as much as which model it is.

\section*{LLM Usage Statement}
Video-language models are the subject of this study (\cref{sec:setup}). In addition, the authors used an AI assistant (Claude, Anthropic) to help with writing and running code for the experiments, searching the literature, making figures, and drafting and editing the text. The authors directed the study, reviewed all results and text, and take full responsibility for the content of the paper.

{
    \small
    \bibliographystyle{ieeenat_fullname}
    \bibliography{main}
}

\clearpage
\appendix
\setcounter{section}{0}
\setcounter{table}{0}
\setcounter{equation}{0}
\renewcommand{\thesection}{S\arabic{section}}
\renewcommand{\thetable}{S\arabic{table}}
\renewcommand{\theequation}{S\arabic{equation}}
\renewcommand{\theHsection}{S\arabic{section}}
\renewcommand{\theHtable}{S\arabic{table}}
\renewcommand{\theHequation}{S\arabic{equation}}
\section*{Appendix}
This appendix gives the proofs of the results in the main text, the details of the noisy-reference correction, the frame-averaging model and the ceiling for choosing whom to ask, a check of repeat runs and reworded prompts, and the tables that did not fit in the paper. Numbers without an S, such as Proposition~\ref{prop:bias} or Sec.~\ref{sec:agree}, refer to the main text.

\section{Where the judge disagrees}
\label{sec:where}
\Cref{tab:where} breaks down the agreement of Qwen3.7 Flash with the evaluator over all decisive votes, by the evaluator's own score gap and by task type (Sec.~\ref{sec:agree}, ``Disagreements are close calls'').

\begin{table}[!ht]
\centering
\footnotesize
\setlength{\tabcolsep}{5pt}
\caption{Where Qwen3.7 Flash (external + wrist, progress vote) agrees with the evaluator, over all 3,327 decisive votes. Top: by the gap between the evaluator's own partial-success scores for the two attempts. Bottom: by task type, from the first verb of the instruction.}
\label{tab:where}
\begin{tabular}{@{}lrr@{}}
\toprule
& Votes & Agreement (\%)\\
\midrule
\multicolumn{3}{@{}l}{\emph{Evaluator score gap}}\\
\quad below 0.1 & 669 & 56.8\\
\quad 0.1 to 0.3 & 1,120 & 73.6\\
\quad 0.3 to 0.6 & 884 & 85.7\\
\quad 0.6 or more & 654 & 94.0\\
\midrule
\multicolumn{3}{@{}l}{\emph{Task type}}\\
\quad Pick and place & 2,096 & 77.9\\
\quad Open, close, press, turn & 666 & 76.3\\
\quad Fold, wipe, pour, use a tool & 319 & 79.0\\
\quad Other & 246 & 75.2\\
\bottomrule
\end{tabular}
\end{table}

\section{A noisy reference}
\label{sec:noisy}
Proposition~\ref{prop:noisy} treats the evaluator's vote as the true preference, flipped with chance $e$ independently of the judge's error. We read $e$ off the re-vote on the 163 clear calls, the sessions with an evaluator winner on which every re-voter picked a side. There the people agree with the evaluator on $a_H=92.9\%$ of their votes. We use three readings.

(i) A re-voter who errs as often as the evaluator, independently, agrees with it when both are right or both are wrong, so $a_H=(1-e)^2+e^2=1-2e(1-e)$ and $e=\tfrac12\bigl(1-\sqrt{2a_H-1}\bigr)=3.7\%$.

(ii) A re-voter who never errs agrees with chance $a_H=1-e$, so $e=7.1\%$. This is the largest $e$ that the re-vote allows under independence: a re-voter who errs with chance $e_r$ gives $e=(1-a_H-e_r)/(1-2e_r)$, which falls as $e_r$ grows whenever $a_H>\tfrac12$.

(iii) The two re-voters both picked a side on 29 shared sessions and disagreed on one. If each errs with chance $e_r$, independently, then $2e_r(1-e_r)=1/29$, so $e_r=1.8\%$ and, by the formula in (ii), $e=5.5\%$.

Inverting Proposition~\ref{prop:noisy}, a judge that agrees with the evaluator on a share $a$ of the same sessions is right with chance $\alpha=(a-e)/(1-2e)$. \Cref{tab:noisy} gives the three readings, with 95\% intervals from 4,000 bootstrap resamples of the clear calls and, for reading (iii), of the shared sessions. The reading moves each judge's accuracy by about three points either way but hardly changes the gap between judges. Gemini 3.8 Flash leads Qwen3.7 Flash with 6+6 frames by 4.3 points in agreement and by 4.6 to 5.0 points in accuracy, as the factor $1/(1-2e)$ predicts, and the interval of the gap includes zero in every reading. A person is right on 96.3\% of clear calls in reading (i), on all of them in (ii) and on 98.2\% in (iii).

\begin{table*}[t]
\centering
\footnotesize
\setlength{\tabcolsep}{6pt}
\caption{Agreement and accuracy against the true preference on the 163 clear calls, under three readings of the evaluator's error rate $e$ (\cref{sec:noisy}). Accuracy is $(a-e)/(1-2e)$ for agreement $a$ (Proposition~\ref{prop:noisy}); brackets: 95\% bootstrap intervals over sessions, capped at 100. Judges use the progress vote in both orders.}
\label{tab:noisy}
\begin{tabular}{@{}lcccc@{}}
\toprule
 & & \multicolumn{3}{c}{Accuracy (\%), with $e$ read from}\\
\cmidrule(l){3-5}
 & Agreement (\%) & (i) re-voter errs like the evaluator & (ii) re-voter never errs & (iii) the two re-voters\\
\midrule
Evaluator error $e$ (\%) & -- & 3.7 {\scriptsize[1.9, 6.0]} & 7.1 {\scriptsize[3.7, 11.3]} & 5.5 {\scriptsize[0.0, 10.4]}\\
\midrule
Qwen3.7 Flash, 6+6 & 85.3 & 88.1 {\scriptsize[82.3, 93.5]} & 91.1 {\scriptsize[85.0, 97.4]} & 89.6 {\scriptsize[83.3, 96.4]}\\
Qwen3.7 Flash, 24+24 & 87.7 & 90.7 {\scriptsize[85.5, 95.6]} & 93.9 {\scriptsize[88.5, 99.6]} & 92.4 {\scriptsize[86.2, 98.6]}\\
Gemini 3.8 Flash, 6+6 & 89.6 & 92.7 {\scriptsize[87.9, 97.0]} & 96.1 {\scriptsize[90.8, 100.0]} & 94.5 {\scriptsize[88.3, 100.0]}\\
\midrule
Gemini 3.8 Flash $-$ Qwen3.7 Flash, 6+6 & +4.3 & +4.6 {\scriptsize[$-$1.3, +10.4]} & +5.0 {\scriptsize[$-$1.4, +11.3]} & +4.8 {\scriptsize[$-$1.4, +10.9]}\\
\bottomrule
\end{tabular}
\end{table*}

Three assumptions limit these numbers. First, the clear calls are chosen by the re-voters, so the evaluator probably errs less often on them than on close calls, and the corrected accuracies hold for clear calls only. Second, errors on hard sessions are probably correlated. If the judge tends to err with the evaluator, agreement overstates the judge's accuracy; if a re-voter tends to err with the evaluator, the re-vote understates $e$, and with it the judge's corrected accuracy. The two effects pull in opposite directions, so we read the three columns as a range, not as an estimate. Third, both re-voters are authors and watched the videos at four times real speed.

\section{Frame averaging}
\label{sec:frames}
\paragraph{Model.}
For a decisive session $s$, let $d_s$ be the evaluator's own partial-success score gap, signed towards the attempt it preferred, so that $d_s<0$ when its vote and its scores disagree. We model the judge's progress gap from $k$ frames per attempt, signed the same way and measured on the scale of the evaluator's scores, as $a_0+d_s+\varepsilon+\eta_k$. Here $a_0$ is an offset, $\varepsilon\sim\mathcal{N}(0,A)$ is an error that more frames cannot remove, such as a misread scene or a difference that the evaluator saw in the room but the cameras miss, and $\eta_k\sim\mathcal{N}(0,B/k)$ is the error of reading progress off $k$ evenly spaced frames. The judge then agrees with the evaluator with chance
\begin{equation}
P(\text{agree}\mid s,k)=\Phi\Bigl(\frac{a_0+d_s}{\sqrt{A+B/k}}\Bigr),
\end{equation}
which rises with $k$ towards $\Phi\bigl((a_0+d_s)/\sqrt{A}\bigr)$: more frames remove only the term $B/k$.

\paragraph{Fit.}
We fit $a_0$, $A$ and $B$ by maximum likelihood to the outcomes $y\in\{0,\tfrac12,1\}$, where $\tfrac12$ is an exact judge tie, with log-likelihood $\sum y\log P+(1-y)\log(1-P)$. The data are the five external + wrist runs of Qwen3.7 Flash, from 2+2 to 24+24 frames ($k=4$ to 48), on the 860 decisive sessions of the 1,000-session subset that have all seven runs. The two external-only runs, with 8 and 12 frames, share $a_0$ and $B$ and get their own $A_{\text{ext}}$. Intervals come from 200 bootstrap resamples of sessions, refitting each time.

\begin{table}[t]
\centering
\footnotesize
\setlength{\tabcolsep}{5pt}
\caption{The frame-averaging model against Qwen3.7 Flash on the 860 decisive sessions of the 1,000-session subset that have all seven runs (\cref{sec:frames}). Agreement counts a judge tie as half, so values sit above the strict ones in the paper and, by closeness, above \cref{tab:where}. $k$: frames per attempt. Limits: 95\% bootstrap intervals over sessions.}
\label{tab:frames}
\begin{tabular}{@{}lrcc@{}}
\toprule
Run & $k$ & Observed (\%) & Model (\%)\\
\midrule
\multicolumn{4}{@{}l}{\emph{External + wrist}}\\
\quad 2+2 & 4 & 75.6 & 76.4\\
\quad 3+3 & 6 & 79.2 & 78.7\\
\quad 6+6 & 12 & 81.6 & 81.8\\
\quad 12+12 & 24 & 83.8 & 83.7\\
\quad 24+24 & 48 & 85.1 & 84.8\\
\multicolumn{4}{@{}l}{\emph{External only}}\\
\quad 8 & 8 & 79.7 & 78.2\\
\quad 12 & 12 & 79.7 & 79.6\\
\multicolumn{4}{@{}l}{\emph{6+6, by evaluator score gap}}\\
\quad below 0.1 & 12 & 64.9 & 68.1\\
\quad 0.1 to 0.3 & 12 & 77.8 & 76.8\\
\quad 0.3 to 0.6 & 12 & 88.0 & 87.2\\
\quad 0.6 or more & 12 & 96.0 & 96.4\\
\midrule
\multicolumn{4}{@{}l}{\emph{Limit as $k\to\infty$}}\\
\quad external + wrist & $\infty$ & -- & 86.1 {\scriptsize[83.7, 88.6]}\\
\quad external only & $\infty$ & -- & 83.0 {\scriptsize[80.2, 86.3]}\\
\bottomrule
\end{tabular}
\end{table}

\paragraph{Results.}
The fit gives $a_0=0.20$, $A=0.18$ (0.11 to 0.30), $B=1.25$ (0.84 to 1.92) and $A_{\text{ext}}=0.25$. \Cref{tab:frames} compares the model with the runs. It matches the five external + wrist runs within 0.8 points and the external-only runs within 1.5. As a check on how it uses $d_s$, it also matches the four closeness bins at 6+6 frames within 3.1 points; the largest miss is the closest bin, where the judge does worse than the model (64.9\% against 68.1\%).

\paragraph{Reading.}
Frame noise equals the persistent error at $k=B/A\approx7$ frames per attempt. It is 37\% of the error variance at 6+6 frames ($k=12$) and 13\% at 24+24 ($k=48$), so each doubling of the frames buys less. The limit as $k\to\infty$ is 86.1\% (83.7 to 88.6), one point above 24+24 frames. With external frames only, the persistent error rises from 0.18 to 0.25 and the limit falls to 83.0\% (80.2 to 86.3), 3.1 points lower (1.0 to 5.2): the wrist view removes error that more frames from one camera cannot average away. The model assumes normal errors and evenly spaced frames that are all equally informative. Frames chosen around events such as a grasp could lower $A$, which the model cannot predict, and it describes one judge only.

\section{The leaderboard by site}
\label{sec:sites}
One site holds 57\% of the 3,666 leaderboard sessions. \Cref{tab:sites} rebuilds both leaderboards on that site alone and without each of the five largest sites in turn. Kendall's $\tau$ stays between 0.72 and 0.78, against 0.67 on all sites. The judge's bias against \texttt{pi05\_droid} stays between $-0.21$ and $-0.36$, and its bias towards \texttt{paligemma\_diffusion\_droid} between $+0.13$ and $+0.22$. In every case at least half of the reversed pairs involve one of these two policies.

\begin{table}[t]
\centering
\footnotesize
\setlength{\tabcolsep}{3.5pt}
\caption{The judge's leaderboard by site (\cref{sec:sites}). Sites are numbered by size; site 1 holds 2,073 of the 3,666 sessions among the nine policies. $\tau$: Kendall's $\tau$ between the judge's and the human Bradley--Terry rankings on the same sessions. $\beta$: the judge's per-policy bias, from regressing its scores on the human ones (Proposition~\ref{prop:bias}c). Reversed: pairs in opposite order, in brackets those involving \texttt{pi05} or \texttt{paligemma\_diffusion}.}
\label{tab:sites}
\begin{tabular}{@{}lrcrrc@{}}
\toprule
Sessions used & $n$ & $\tau$ & $\beta_{\texttt{pi05}}$ & $\beta_{\texttt{diffusion}}$ & Reversed\\
\midrule
All sites & 3,666 & 0.67 & $-$0.26 & +0.15 & 6 (5)\\
Site 1 only & 2,073 & 0.78 & $-$0.21 & +0.13 & 4 (2)\\
Without site 1 & 1,593 & 0.72 & $-$0.36 & +0.22 & 5 (3)\\
Without site 2 & 3,181 & 0.72 & $-$0.27 & +0.15 & 5 (4)\\
Without site 3 & 3,296 & 0.78 & $-$0.23 & +0.13 & 4 (3)\\
Without site 4 & 3,476 & 0.78 & $-$0.26 & +0.16 & 4 (3)\\
Without site 5 & 3,533 & 0.72 & $-$0.27 & +0.15 & 5 (4)\\
\bottomrule
\end{tabular}
\end{table}

\section{Proofs}
\label{sec:proofs}
\paragraph{Proposition~\ref{prop:bias}.}
(a) The judge votes for $i$ when the human does and the judge is right, or when the human does not and the judge errs, so $p_{ij}=(1-e_{ij})q_{ij}+e_{ij}(1-q_{ij})$ and $p_{ij}-\tfrac12=(1-2e_{ij})(q_{ij}-\tfrac12)$. For $e_{ij}<\tfrac12$ this has the sign of $q_{ij}-\tfrac12$.

(b) When every pair meets $n$ times, the Bradley--Terry likelihood equations set each policy's fitted wins equal to its observed wins $w_i$: $\sum_{j\neq i}\sigma(\hat\theta_i-\hat\theta_j)=w_i/n$~\cite{zermelo1929,ford1957}. If $\hat\theta_i>\hat\theta_k$, each term on the left is larger for $i$ than for $k$: against every other $j$, and in their own match, where $\sigma(\hat\theta_i-\hat\theta_k)>\sigma(\hat\theta_k-\hat\theta_i)$. So $w_i>w_k$, and the fit orders the policies by their total wins. In the limit of many votes, the judge's wins per match tend to $\sum_{j\neq i}p_{ij}=(K-1)e+(1-2e)\sum_{j\neq i}q_{ij}$, which, by the same argument applied to $\theta$, rises with $\theta_i$. The judge's fit thus orders the policies as $\theta$ does.

(c) The judge's votes then follow a Bradley--Terry model with scores $\phi=c\theta+\beta$, and the fit, which is consistent when the comparison graph is connected, tends to $\phi$ up to a constant. A pair with $\theta_i>\theta_j$ is reversed if and only if $\phi_j>\phi_i$, that is, $\beta_j-\beta_i>c(\theta_i-\theta_j)$.

\paragraph{Proposition~\ref{prop:ppi}.}
Write $V_h=\mathrm{Var}(h)$, $V_j=\mathrm{Var}(\hat{j})$ and $C=\mathrm{Cov}(h,\hat{j})$. The two means use different sessions, so the estimate has variance
\begin{equation}
\frac{\lambda^2V_j}{N}+\frac{V_h-2\lambda C+\lambda^2V_j}{n}.
\end{equation}
Setting its derivative in $\lambda$ to zero gives $\lambda^\star=C/\bigl((1+n/N)V_j\bigr)$, where the variance equals $V_h/n-\lambda^\star C/n=\frac{V_h}{n}\bigl(1-\frac{N}{N+n}\rho^2\bigr)$. The human-only mean of $m$ votes has variance $V_h/m$, so the best estimate is worth $m=n/(1-\frac{N}{N+n}\rho^2)<n/(1-\rho^2)$ human votes.

\paragraph{Corollary~\ref{cor:tau}.}
Let $x_i$ be session $i$'s row of the Bradley--Terry design, $q_i$ the fitted chance of its vote, $H$ the Fisher information of the human fit and $m_i=1$ for a decisive human vote and 0 for a human tie. To first order, the prediction-powered estimate of a contrast $a^\top\theta$ is $a^\top\theta$ plus a prediction-powered mean of the projected human terms $z_i=u_im_i(q_i-h_i)$ and judge terms $w_i=u_i(q_i-\hat{j}_i)$, with $u_i=x_i^\top H^{-1}a$~\cite{angelopoulos2026ppipp}. Proposition~\ref{prop:ppi} applied to $z$ and $w$ shows that the contrast has at least the variance of the human-only fit with $n/(1-\rho_a^2)$ votes, and so, since $\rho_a^2\le\rho^{\star2}$, at least that with $n/(1-\rho^{\star2})$ votes. Kendall's $\tau$ over $K$ policies is $1-4M/(K(K-1))$, with $M$ the number of misordered pairs, so $\mathbb{E}\,\tau=1-4\sum_a P(a\text{ misordered})/(K(K-1))$. An asymptotically normal, unbiased estimate of a contrast with true value $\mu_a\neq0$ and standard deviation $s_a$ is misordered with chance $\Phi(-|\mu_a|/s_a)$, which grows with $s_a$. Every pair is thus at least as likely to be misordered as by the human-only fit with $n/(1-\rho^{\star2})$ votes, and $\mathbb{E}\,\tau$ is at most that fit's.

\paragraph{Proposition~\ref{prop:active}.}
Within stratum $c$, with $n_c$ human votes and $N_c$ judge-only sessions, Proposition~\ref{prop:ppi} gives the stratum mean a variance of at least $\mathrm{Var}(h\mid c)(1-\frac{N_c}{N_c+n_c}\rho_c^2)/n_c\ge\sigma_c^2/n_c$, with equality at the best $\lambda_c$ as $N_c\to\infty$. With $N\gg n$, the judge votes on all sessions fix the shares $W_c$, so the overall mean $\sum_cW_c\mu_c$ has variance at least $V=\sum_cW_c^2\sigma_c^2/n_c$. By the Cauchy--Schwarz inequality,
\begin{equation}
\Bigl(\sum_cW_c\sigma_c\Bigr)^2=\Bigl(\sum_c\frac{W_c\sigma_c}{\sqrt{n_c}}\sqrt{n_c}\Bigr)^2\le V\sum_cn_c=Vn,
\end{equation}
with equality if and only if $n_c\propto W_c\sigma_c$. The human-only mean of $m$ random votes has variance $\mathrm{Var}(h)/m$, so the design is worth at most $\mathrm{Var}(h)/(\sum_cW_c\sigma_c)^2$ times its $n$ human votes. For Bradley--Terry contrasts, $h$ and $\hat{j}$ are replaced by $z$ and $w$ as in Corollary~\ref{cor:tau}.

\section{Choosing whom to ask}
\label{sec:active}
For each of the 36 contrasts between two policies we take the terms $z_i$ and $w_i$ of Corollary~\ref{cor:tau} and apply Proposition~\ref{prop:active} with strata from the quartiles or deciles of the judge's confidence $|\Delta_i|$, its progress gap averaged over both orders. \Cref{tab:active} gives the multipliers. They are ceilings: they assume that each stratum's $\sigma_c$ and best $\lambda_c$ are known before any human votes, so a real design would gain less. Stratifying alone, with human votes spread in proportion to stratum size, raises the largest multiplier from 1.47 to 1.57. Spending more votes where $\sigma_c$ is large raises it to 1.75 with quartiles and to 1.89 with deciles. The largest of 36 noisy multipliers is biased upwards, and its bootstrap interval over 100 resamples, 1.67 to 2.79, is skewed upwards, as is that of $\rho^\star$ in Corollary~\ref{cor:tau}. Over 500 resamples, humans only at 17.5\% and 18.9\% of sessions reach $\tau=0.79$ and $0.80$ (95\% ranges 0.50 to 1.0 and 0.56 to 1.0), against 0.76 at the 14.7\% of Corollary~\ref{cor:tau} and 0.71 at 10\%.

\begin{table}[t]
\centering
\footnotesize
\setlength{\tabcolsep}{3pt}
\caption{What prediction-powered designs are worth, in multiples of their human votes, over the 36 contrasts between pairs of policies (\cref{sec:active}). Strata: quartiles or deciles of the judge's confidence $|\Delta|$. The first four rows are ceilings, which assume each stratum's $\sigma_c$ and best $\lambda_c$ are known; the last two are the designs of the paper at a 10\% budget. The largest quartile multiplier has a 95\% bootstrap interval of 1.67 to 2.79.}
\label{tab:active}
\begin{tabular}{@{}lcc@{}}
\toprule
Design & Median & Largest\\
\midrule
Uniform sampling, best $\lambda$ (Corollary~\ref{cor:tau}) & 1.38 & 1.47\\
Quartiles, $n_c\propto W_c$, best $\lambda_c$ & 1.49 & 1.57\\
Quartiles, $n_c\propto W_c\sigma_c$, best $\lambda_c$ & 1.58 & 1.75\\
Deciles, $n_c\propto W_c\sigma_c$, best $\lambda_c$ & 1.63 & 1.89\\
\midrule
Uniform sampling, $\lambda=1$ & 1.03 & 1.09\\
Confidence-weighted sampling, $\lambda=1$ & 0.84 & 0.96\\
\bottomrule
\end{tabular}
\end{table}

The designs in the paper fix $\lambda=1$. With inclusion chances $\pi_i$ of mean $f$ and residuals $r_i=z_i-\lambda w_i$, the inverse-probability estimate of a contrast has variance proportional to $\mathrm{Var}(z)+\mathbb{E}\bigl[(1-\pi_i)r_i^2/\pi_i\bigr]$, against $\mathrm{Var}(z)/f$ for humans only at the same budget; the multiplier is their ratio. At $f=10\%$, uniform sampling ($\pi_i=f$) gives multipliers from below 1 to 1.09 (median 1.03; 13 of the 36 contrasts below 1). The confidence-weighted sampling of Sec.~\ref{sec:hybrid} gives multipliers below 1 for all 36 contrasts (median 0.84), which is why active fitting did no better than humans only.

\section{Repeat runs and reworded prompts}
\label{sec:robust}
The main runs use one prompt and one call per session and viewing order, at temperature 0. To see how much the results depend on this, we reran Qwen3.7 Flash with external and wrist frames, in both orders, on the 1,000-session subset three more times: once with the same prompt, and once with each of two rewordings of the instruction that keep its meaning and the requested JSON answer. The instruction of the main runs reads: ``You are judging a real-robot evaluation. Two robot policies each attempted the same task, one after the other, from a similar starting scene. Task: [task]. Below are frames in time order from each attempt (external camera, then wrist camera). Judge mainly whether each attempt completed the task, then how much progress it made.'' The two rewordings read:
(1) ``Two robot policies tried the same task one after another, starting from nearly the same scene. The task was: [task]. You will see frames in time order from each try (external camera, then wrist camera). First decide whether each try finished the task, then how far it got.''
(2) ``These images come from a real-robot test in which two control policies attempted the task [task] in turn, each from a similar initial scene. Frames from each attempt are shown in temporal order (external camera, then wrist camera). Rate each attempt mainly on whether it completed the task and secondarily on its partial progress.''
The frames are extracted from the same videos with the same settings, and every call of the repeat run has the same number of prompt tokens as the original call.

\begin{table}[t]
\centering
\footnotesize
\setlength{\tabcolsep}{3.5pt}
\caption{Qwen3.7 Flash (external + wrist frames, both orders) rerun on the 1,000-session subset, 863 sessions with a human winner (\cref{sec:robust}). \emph{Progress}: agreement of the progress vote (\%); \emph{Difference}: paired difference from the original run, with a 95\% bootstrap interval over sessions; \emph{Direct}: agreement of the direct verdict (\%); \emph{Changed}: share of sessions whose progress vote differs from the original run (\%); $\rho$: rank correlation of progress scores with the evaluator's partial-success scores.}
\label{tab:robust}
\begin{tabular}{@{}lccccc@{}}
\toprule
Run & Progress & Difference & Direct & Changed & $\rho$\\
\midrule
Original & 77.6 & -- & 65.5 & -- & 0.69\\
Repeat & 77.4 & $-$0.2 {\scriptsize[$-$1.9, +1.4]} & 65.6 & 9.2 & 0.68\\
Reworded 1 & 77.5 & $-$0.1 {\scriptsize[$-$2.1, +1.7]} & 65.1 & 13.8 & 0.67\\
Reworded 2 & 79.3 & +1.6 {\scriptsize[$-$0.3, +3.6]} & 68.7 & 14.5 & 0.66\\
\bottomrule
\end{tabular}
\end{table}

\Cref{tab:robust} gives the results. Agreement moves by at most 1.6 points, and all three paired intervals include zero. The progress vote beats the direct verdict by 10.5 to 12.4 points in every run, and the rank correlation with the evaluator's scores stays between 0.66 and 0.69. Single votes are less stable. Even with the same prompt at temperature 0, the hosted model returns the same two scores in only 49\% of calls, and 9.2\% of sessions change their progress vote; with the rewordings, 13.8\% and 14.5\% do. These are close calls: the sessions that change have a median progress gap of 2.5 to 5 points in the original run, against 30 to 32.5 for the rest, and a median evaluator score gap of 0.10, against 0.25. In 62 of the 92, 96 of the 138 and 89 of the 145 changed sessions, one of the two runs is an exact tie. The agreement we report is thus robust to rewording and to run-to-run variation, while single close calls are not, which is one more reason to average both orders and to send close calls to people.

\end{document}